\documentclass[ASNA,twocolumn]{USG} %
\usepackage{anyfontsize}

\usepackage{colortbl}   %
\usepackage{xcolor}     %

\usepackage{steinmetz}
\graphicspath{{./images/}}

\usepackage{xspace}
\newcommand{\hudini}{\textup{hudini}\xspace}
\newcommand{\privateset}{MC-Xi\xspace}

\newcommand{\labelrule}{%
  \leaders\hrule height \dimexpr.55ex+\cmidrulewidth\relax depth -.55ex%
  \hskip 0pt plus 1filll\relax}

\newcommand{\grouplabel}[1]{%
  \multicolumn{3}{@{}c@{}}{%
    \labelrule\hspace{0.6em}\emph{#1}\hspace{0.6em}\labelrule\kern0pt}}

\makeatletter
\newcommand{\showfontsize}{\f@size pt}
\makeatother

\specialissue{AE-CAI | CARE | OR 2.0 | PRiSM}

\articletype{PREPRINT}%
\historydates{}

\begin{document}

\title{\hudini: Recovering da Vinci Xi System State from the Heads-Up Display in Surgical Video}
\transtitle{hudini: Recovering da Vinci Xi System State from the Heads-Up Display in Surgical Video}

\author[1,2]{Claas de Boer}[https://orcid.org/0000-0002-1841-8099]
\author[1,2]{Gregor Just}[https://orcid.org/0009-0009-7822-9300]
\author[1,2]{Alexander C. Jenke}[https://orcid.org/0000-0002-4675-417X]
\author[1]{Simon L. Crämer}[https://orcid.org/0009-0006-9576-3888]
\author[1,3,4]{Johanna Brandenburg}[https://orcid.org/0000-0001-6486-5810]
\author[4]{Antonia Kraneis}
\author[1,3,4]{André Schulze}
\author[5,6]{Rosa Klotz}
\author[1,3,4]{Martin Wagner}[https://orcid.org/0000-0002-9831-9110]
\author[1,2,3]{Sebastian Bodenstedt}[https://orcid.org/0000-0002-2203-9729]
\author[1,3]{Stefanie Speidel}[https://orcid.org/0000-0002-4590-1908]

\authormark{DE BOER \textsc{et al.}}
\titlemark{\hudini: Xi System State from Video}

\address[1]{\orgdiv{Department of Translational Surgical Oncology}, \orgname{National Center for Tumor Diseases (NCT), NCT/UCC Dresden, a partnership between DKFZ, Faculty of Medicine and University Hospital Carl Gustav Carus, TUD Dresden University of Technology, and Helmholtz-Zentrum Dresden-Rossendorf (HZDR)}, \orgaddress{\country{Germany}}}
\address[2]{\orgdiv{Faculty of Medicine and University Hospital Carl Gustav Carus}, \orgname{TUD Dresden University of Technology}, \orgaddress{\state{Dresden}, \country{Germany}}}
\address[3]{\orgdiv{The Centre for Tactile Internet with Human-in-the-Loop (CeTI)}, \orgname{TUD Dresden University of Technology}, \orgaddress{\state{Dresden}, \country{Germany}}}
\address[4]{\orgdiv{Department of Visceral, Thoracic, and Vascular Surgery}, \orgname{Faculty of Medicine and University Hospital Carl Gustav Carus, TUD Dresden University of Technology}, \orgaddress{\state{Dresden}, \country{Germany}}}
\address[5]{\orgdiv{Department of General, Visceral and Transplantation Surgery}, \orgname{Heidelberg University Hospital}, \orgaddress{\state{Heidelberg}, \country{Germany}}}
\address[6]{\orgdiv{Study Center of the German Society of Surgery}, \orgname{Heidelberg University Hospital}, \orgaddress{\state{Heidelberg}, \country{Germany}}}

\corres{Claas de Boer (\email{claas.deboer@nct-dresden.de})}


\abstract[ABSTRACT]{
Video from robot-assisted surgery can capture more than the endoscopic scene.
Da Vinci Xi recordings may include the heads-up display, an optional overlay showing the robotic system state, including mounted instruments, arms under surgeon control, energy-pedal activation, and instrument location relative to the endoscope.
Proprietary robot logs are often unavailable, yet these recordings already hold this state in their pixels.

We present \hudini, an open-source framework that recovers this state from archived video alone.
It localizes and reads the interface elements, including per-arm status pods, popups, banners, and detached indicators.
We developed \hudini on 44 private cases from two European university hospitals and evaluated it on public datasets (DSAD, hSDB-instrument, and SurgVU), for which we provide interface annotations.

On these datasets, \hudini localized interface elements with border F1 scores of at least 95.3\% and read pod-level signals with at least 99\% accuracy.
It recovered 97.7--98.5\% of off-screen indicators with the correct arm digit.
It detected tool-association indicators with F1 scores of 85.8--97.2\% and assigned the correct arm digit to at least 99.2\% of them.
It also flags popups that may reveal account names for redaction.

\hudini enriches existing surgical video with system-state metadata for retrospective analysis, curation, and privacy-preserving sharing.
}

\copyright{This is the accepted version of an article presented at AE-CAI 2026, a MICCAI workshop. The article will appear in Healthcare Technology Letters. The publisher has not copyedited or typeset this version.}

\maketitle

\section{Introduction}

\begin{figure*}[t]
\centerline{\includegraphics[width=\linewidth]{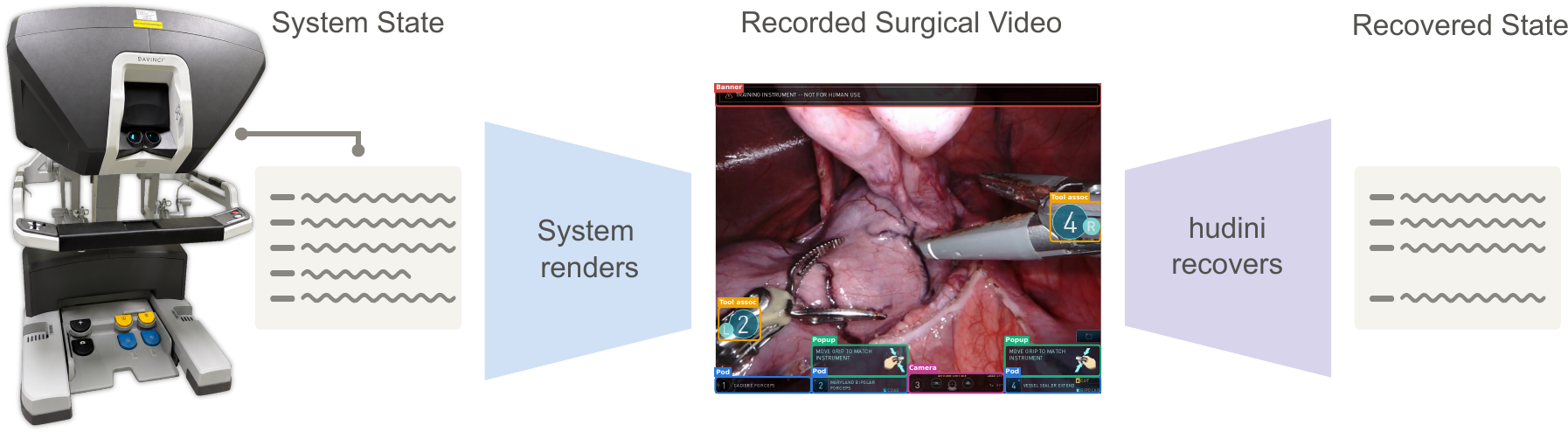}}
\caption{The da Vinci Xi renders its system state into the heads-up display, and recorded video preserves it there. \hudini{} parses the interface elements, here a banner, status pods, popups, and two tool-association indicators, and recovers the state as structured metadata.\label{fig:concept}}
\end{figure*}

Surgical Data Science methods for robot-assisted minimally invasive surgery~\cite{haidegger2022robotassisted} depend on knowledge of intraoperative events for workflow recognition, scene understanding, performance assessment, or safety monitoring \cite{maier-hein2022surgicala, eckhoff2023sages}.
This knowledge is typically obtained through manual annotation, which is slow, expert-bound, and a recognized bottleneck \cite{maier-hein2022surgicala}.
Yet much of it is already tracked by the robotic system as structured state, including which instrument is mounted on each arm, whether an arm is under surgeon control, when a foot pedal activates an energy function, and whether the endoscope is being moved.
During da Vinci Xi surgery, the system renders this state as a heads-up display over the endoscopic video.
The most prominent elements are the \textit{status pods}, one small rectangular panel per robotic arm along the lower image edge (Figure~\ref{fig:concept}).
Recording the display is optional, but when preserved in archived surgical video, it creates an opportunity to recover system state retrospectively from video alone.

Robot data logs provide system state directly \cite{hung2018development, zia2026surgical}, but are often unavailable for retrospective studies, because their acquisition depends on institutional infrastructure, proprietary or research interfaces, privacy constraints, and protocols established before surgery.
Prior video-based work has approached the Xi display in two main ways.
One line of work localizes the display in order to mask it, preventing downstream models from learning from the interface rather than the surgical field \cite{qayyum2023segcrop, Che_2026_CVPR_LEMON, zia2026intuitive}.
A second line extracts selected signals, such as camera activation or pedal states, for individual applications~\cite{jenke2025xicad, sato2025objective, hashemi2023acquisitiona, weerasinghe2026midasa}.

These approaches demonstrate that system state can be recovered from the display, but each exposes only the signals required for its target application, while masking removes the interface altogether.
Consequently, much of the state routinely presented to the surgeon during surgery remains locked in the pixels of archived video and unavailable for reuse in Surgical Data Science.

We present \hudini, an open-source computer-vision framework for recovering structured system-state metadata from the Xi display in archived surgical video without requiring proprietary robot logs.
Within a unified framework, \hudini localizes and interprets multiple interface elements to produce frame-level metadata describing instrument identity and activity, foot-pedal activation, endoscope state, and off-screen and tool-association indicators not addressed by prior parsers.

We develop \hudini{} using a private collection of surgical videos from two European university hospitals and evaluate its components on three public datasets.
Because these datasets were not created for interface parsing, we provide additional annotations for the evaluated interface elements.
Beyond retrospective analysis, we show how \hudini{} supports privacy-preserving video sharing by flagging popup messages into which the Xi renders the configured account name.
We release the framework, the weights of all trained models, and our interface annotations for the public datasets under a permissive open-source license.

\section{Related Work}\label{sec:related-work}
Several existing systems retrospectively parse the Xi display, each tailored to a specific downstream task.
Sato et al.~\cite{sato2025objective} parse the status pods at fixed image coordinates for skill assessment, extracting activation, energy use, and four instrument types using color thresholds, optical character recognition (OCR), and template matching.
XiCAD~\cite{jenke2025xicad} applies a convolutional neural network (CNN) to the four pod crops to simultaneously identify the endoscope pod and classify its activation state.
Hashemi et al.~\cite{hashemi2023acquisitiona} propose counting system events by matching user-provided template crops, releasing their tooling without evaluating the extraction itself.
MiDAS~\cite{weerasinghe2026midasa} similarly uses template matching to validate a hardware pedal sensor, extracting foot-pedal states beyond the two energy pedals parsed by \hudini.
Whereas these methods address fixed subsets of the interface for specific applications, \hudini is designed as a task-agnostic framework that localizes and interprets multiple interface elements and exposes their signals as structured system-state metadata for downstream use.

Complementary to retrospective extraction, system state can also be captured prospectively at the source, whether through Intuitive's dVLogger~\cite{hung2018development, zia2026surgical}, open research platforms such as the dVRK~\cite{kazanzides2014opensource, oh2024comprehensive}, or external sensor setups~\cite{hashemi2023acquisitiona, weerasinghe2026midasa}.
These setups can capture more than the display conveys, but they must be in place before surgery, and dVLogger access has generally required collaboration with the manufacturer~\cite{dettorre2021accelerating}.
\hudini{} addresses video that already exists.

Finally, anonymization pipelines prepare surgical video for sharing by detecting or removing extracorporeal scenes that may reveal patients, staff, or the operating room environment~\cite{debacker2024privacyproofa, schulze2023ensuring, lavanchy2023preserving, bastian2023disguisor, flouty2018faceoff}.
Deidentification guidance lists on-screen text as potentially identifying information that should be removed~\cite{tollefson2024defining}, while Endoshare~\cite{arboit2026endoshare} highlights screen elements embedded by video hardware as an unresolved challenge for automated anonymization.
\hudini{} addresses one such element, a popup that renders the configured account name, by flagging affected frames with redaction-ready boxes (Section~\ref{sec:res-redaction}).

\section{Materials and Methods}\label{sec:materials-n-methods}
\subsection{The Xi Display as a Data Source}\label{sec:overview}

\begin{figure*}[!t]
\centerline{%
\begin{minipage}[t]{.245\textwidth}\centering
\includegraphics[width=\linewidth]{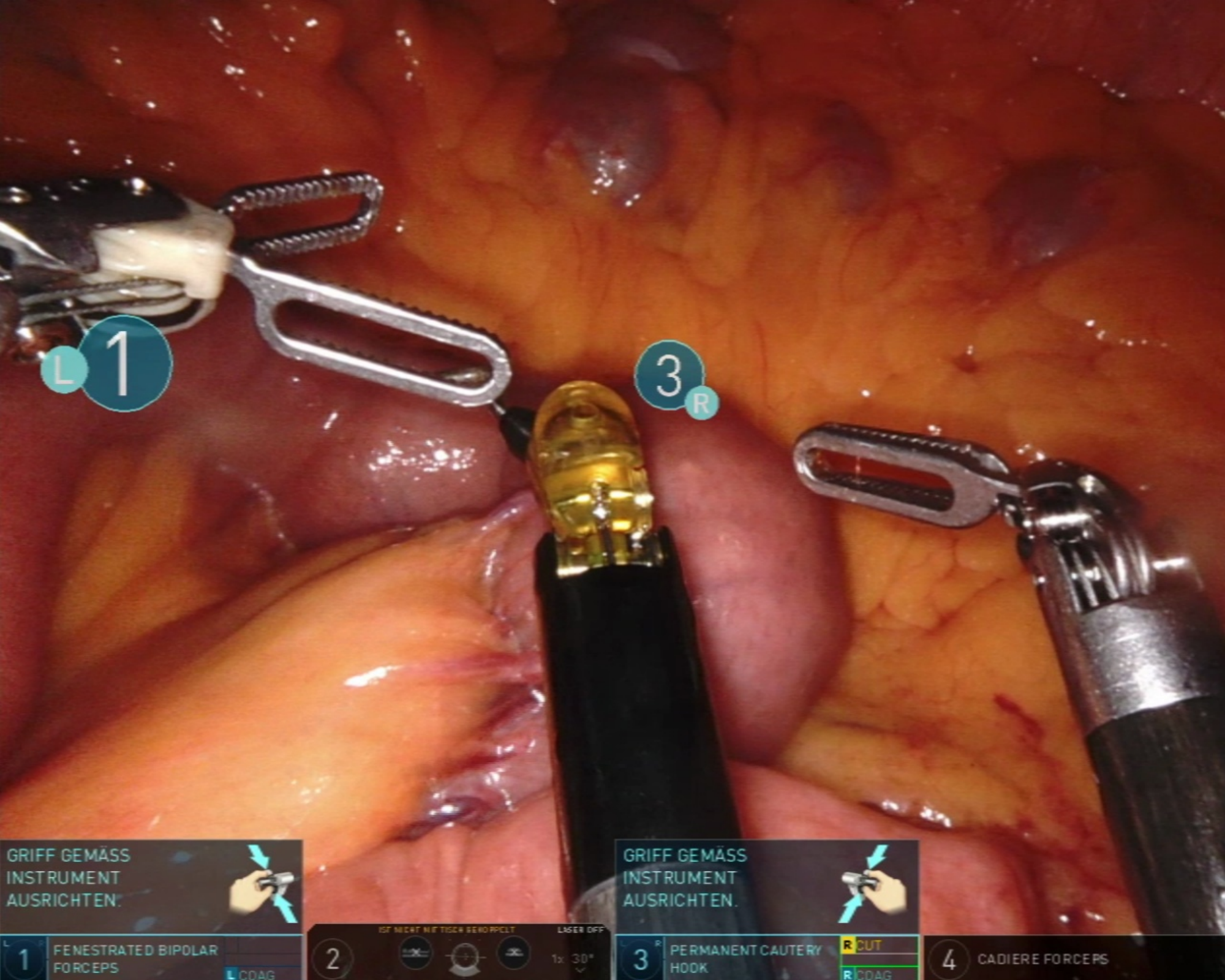}\\
{\footnotesize (a)}
\end{minipage}\hfill
\begin{minipage}[t]{.245\textwidth}\centering
\includegraphics[width=\linewidth]{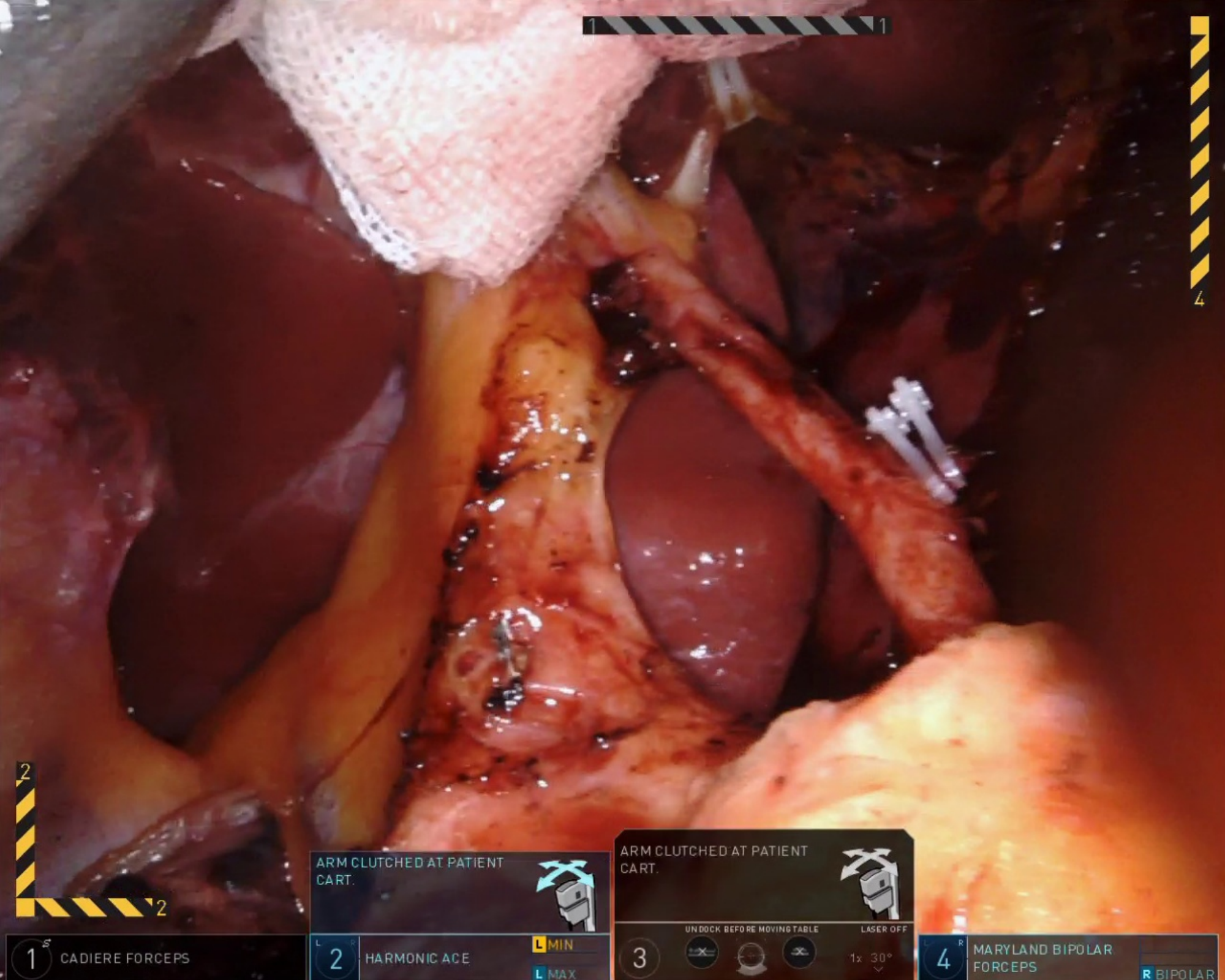}\\
{\footnotesize (b)}
\end{minipage}\hfill
\begin{minipage}[t]{.245\textwidth}\centering
\includegraphics[width=\linewidth]{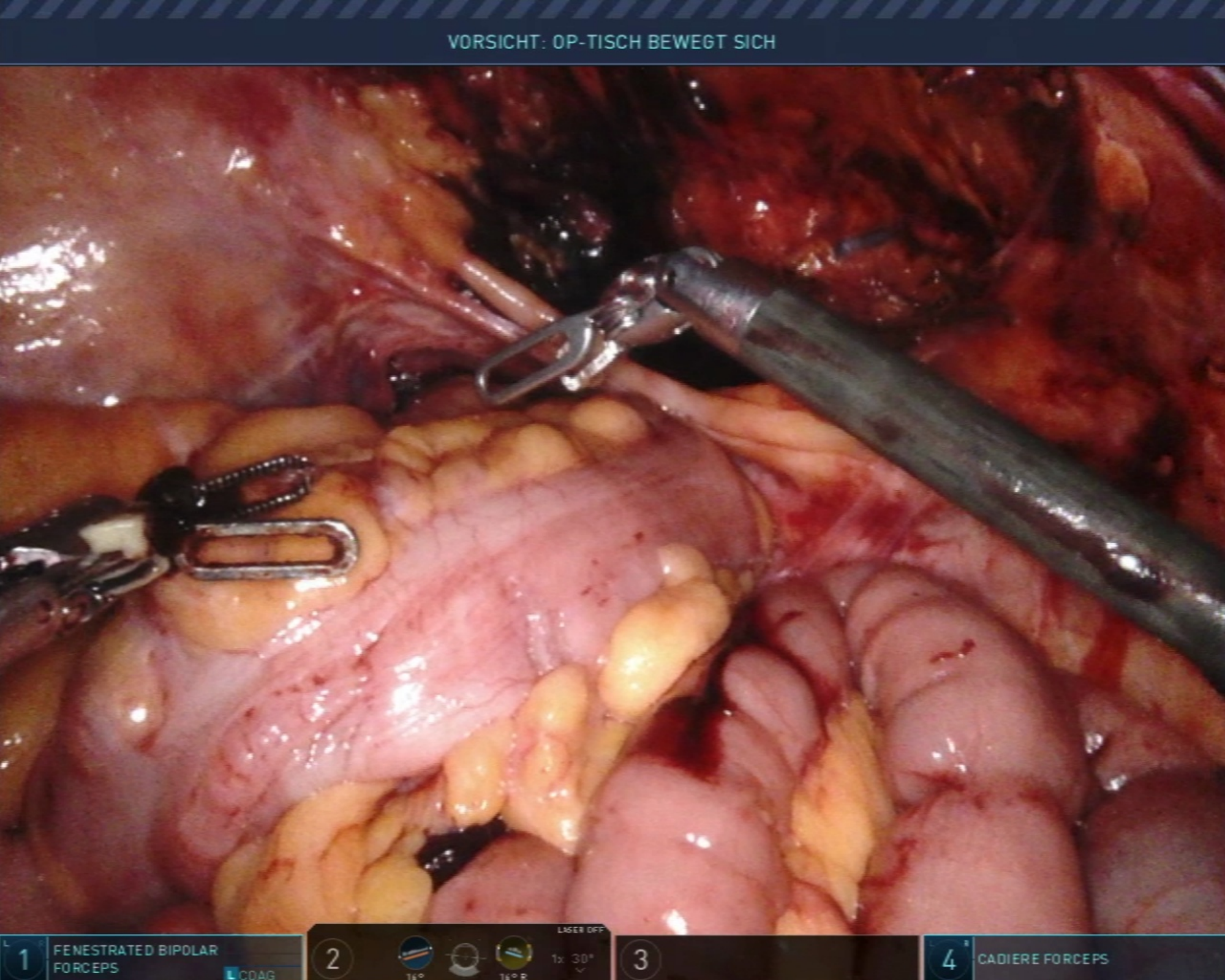}\\
{\footnotesize (c)}
\end{minipage}\hfill
\begin{minipage}[t]{.245\textwidth}\centering
\includegraphics[width=\linewidth]{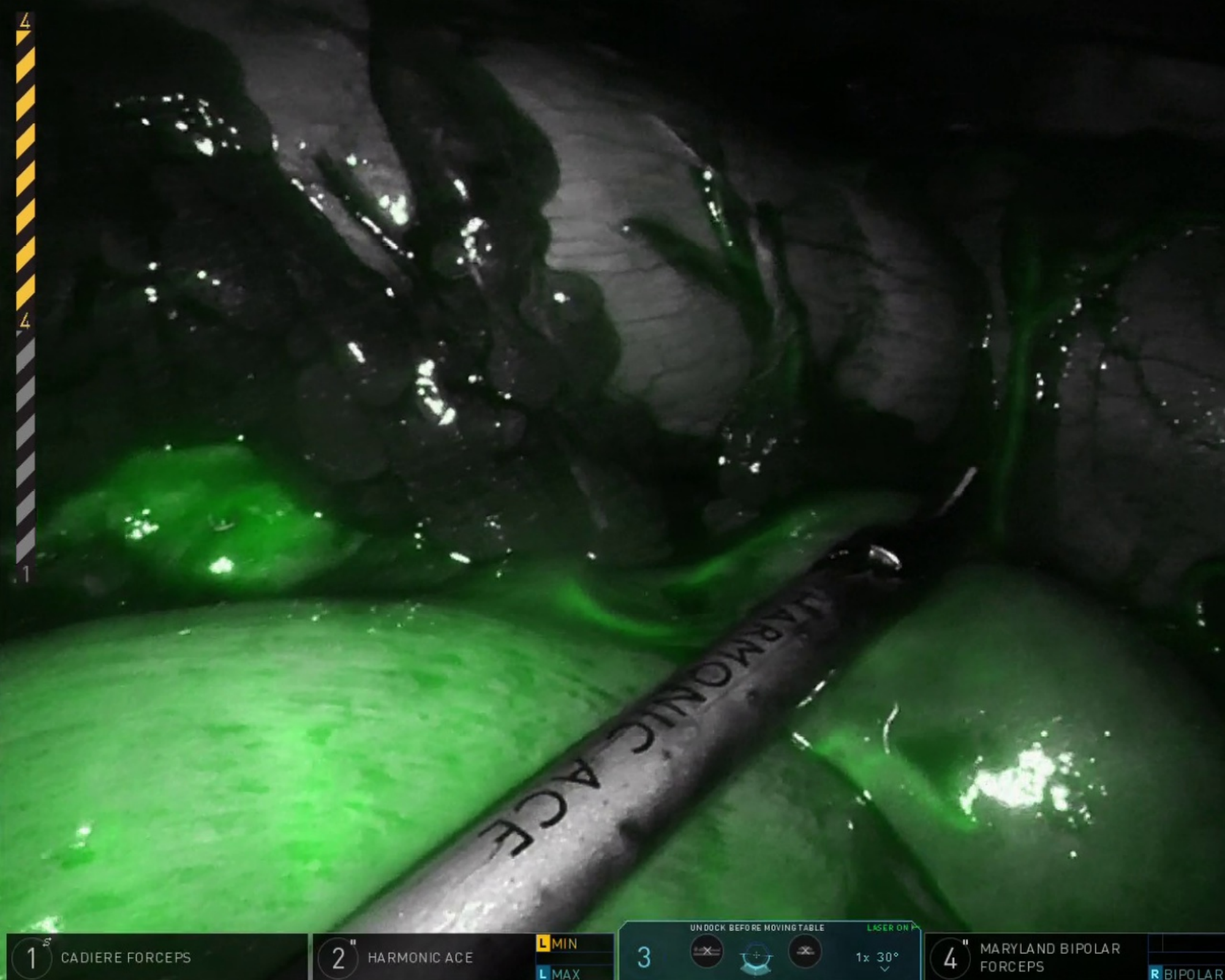}\\
{\footnotesize (d)}
\end{minipage}}
\caption{Example Xi frames. (a)~Three instruments with tool-association indicators on the two under surgeon control (DSAD). (b)~Three active off-screen indicators, one corner-wrapped (hSDB-instrument). (c)~A table-motion banner in the German interface (DSAD). (d)~Firefly fluorescence imaging with the \textsc{laser on} readout and an active and an inactive off-screen indicator (hSDB-instrument). Best viewed zoomed in.\label{fig:frame-examples}}
\end{figure*}

Unlike the endoscopic scene it overlays, the heads-up display is rendered by software.
Each element appears with fixed geometry, consistent colors, and a finite vocabulary of digits, states, and messages.
This regularity lets \hudini{} read the display with color rules, compact image classifiers, and OCR (Figure~\ref{fig:concept}).
Status pods, popup messages, and banners form a fixed scaffold anchored to the image edges, while detached indicators move with the arms and are localized with object detectors.
Popup, banner, and pod-message text may depend on the configured system language, whereas instrument names and pedal labels are rendered in English.
Figure~\ref{fig:frame-examples} shows example frames covering the parsed elements.

\textbf{Status pods.} The four pods occupy fixed columns along the lower image edge, three for instrument arms and one for the endoscope.
Each pod displays an arm digit from 1 to 4.
Because robotic arms may be reassigned between columns, \hudini{} uses this digit, rather than the column position, as the arm identifier.
Instrument pods additionally encode the mounted instrument, activation of the yellow and blue energy pedals where applicable, and the arm state, which is color-coded as \textit{active}, \textit{inactive}, or \textit{warning}.
\hudini{} identifies the endoscope pod by its greater height and parses its arm digit and state.

\textbf{Popup messages.} Popups are transient messages stacked above the pod to which they refer.

\textbf{Banners.} System-status banners are also transient and span the upper image width, announcing system-level events such as table motion.

\begin{figure*}[htb]
\centerline{\includegraphics[width=\linewidth]{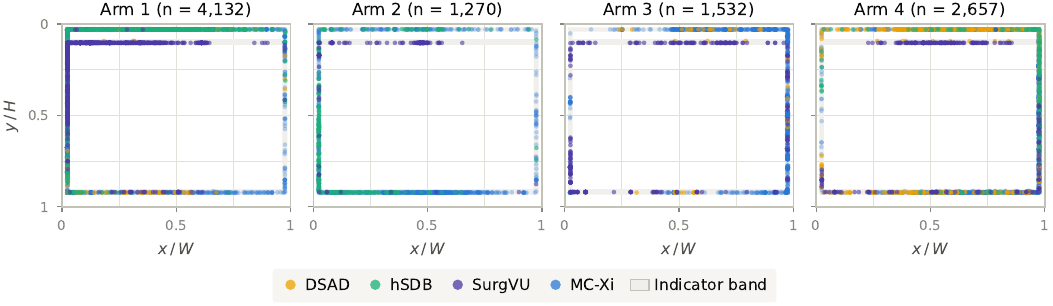}}
\caption{Center points of all annotated off-screen indicators in normalized image coordinates, split by arm and colored by dataset. The indicators sit on a ring inset from the image border. The second row of points below the top edge is the ring's top segment, displaced downward by a system banner.\label{fig:offscreen-scatter}}
\end{figure*}

\begin{figure*}[htb]
\centerline{\includegraphics[width=\linewidth]{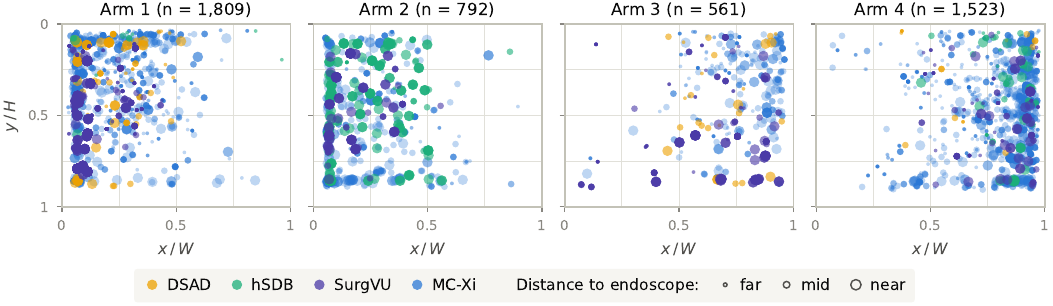}}
\caption{Center points of all annotated tool-association indicators in normalized image coordinates, split by arm and colored by dataset. Marker size follows the indicator's depth scaling, larger meaning closer to the endoscope.\label{fig:toolassoc-scatter}}
\end{figure*}

\textbf{Detached indicators.} \hudini{} detects the two indicator types that render the system's kinematic knowledge of its arms into the image.
Parsing them recovers where instruments are located relative to the endoscope without scene analysis.
An \textit{off-screen indicator} points toward an instrument outside the field of view.
It appears as a hazard-striped bar on the side that faces the instrument, and it wraps into an L shape at a corner (Figure~\ref{fig:frame-examples}b).
The bars lie on an invisible rectangular ring, inset from the image border (Figure~\ref{fig:offscreen-scatter}).
Yellow-and-black stripes mark an active arm, gray-and-black stripes an inactive one (Figure~\ref{fig:frame-examples}d), and the arm digit is printed at both bar ends.
Popups are rendered on top of the indicators, so bars along the bottom edge can be partly hidden.
A \textit{tool-association indicator} marks an instrument inside the field of view whose hand control has not yet been matched.
It is drawn over or near the instrument wrist as a circular arm-digit badge (Figure~\ref{fig:frame-examples}a) that scales with depth, larger when the instrument is closer to the endoscope (Figure~\ref{fig:toolassoc-scatter}).

Interface elements associated with a second surgeon or console, including virtual pointers and telestration lines, are outside the scope of this work.

\subsection{Datasets and Interface Annotations}\label{sec:datasets-n-annotations}
We annotated the interface elements in three public datasets and one private video collection, summarized in Table~\ref{tab:datasets}.
The public sources are the Dresden Surgical Anatomy Dataset (DSAD)~\cite{carstens2023dresdena}, the hSDB-instrument Xi subset~\cite{yoon2021hsdbinstrument}, and the SurgVU challenge dataset~\cite{zia2026surgical}.
DSAD and hSDB-instrument are frame datasets.
From SurgVU, we annotated five videos sampled at 1~fps.

\begin{table*}[!h]%
\caption{Datasets and interface-element annotation counts. For partially annotated datasets, cases are given as annotated\,/\,available. Each frame contributes four status pods, one of which is the endoscope pod.\label{tab:datasets}}
\small
\begin{tabular*}{\textwidth}{@{\extracolsep\fill}llrrrrrrr@{}}
\toprule
& & & & & \multicolumn{2}{@{}l}{\textbf{Messages}} & \multicolumn{2}{@{}l}{\textbf{Indicators}} \\\cmidrule{6-7}\cmidrule{8-9}
\textbf{Dataset} & \textbf{Access} & \textbf{Cases} & \textbf{Frames} & \textbf{Pods} & \textbf{Popups} & \textbf{Banners} & \textbf{Off-screen} & \textbf{Tool-assoc.} \\
\midrule
DSAD~\cite{carstens2023dresdena}    & \href{https://huggingface.co/datasets/nct-tso/dsad}{Public}  & 32 & 13{,}195  & 52{,}780  & 1{,}213  & 743 & 576     & 118   \\
hSDB-instrument~\cite{yoon2021hsdbinstrument} & \href{https://hsdb-instrument.github.io/}{Public}  & 11 & 19{,}314  & 77{,}256  & 2{,}064  & 593 & 807     & 267   \\
SurgVU~\cite{zia2026surgical} & \href{https://arxiv.org/abs/2501.09209v2}{Public}$^{\rm a}$ & 5\,/\,155 & 21{,}264 & 85{,}056 & 4{,}523 & 19{,}224 & 1{,}248 & 1{,}199 \\
\privateset & Private & 44 & 134{,}538 & 538{,}152 & 29{,}174 & 1{,}992 & 4{,}526 & 3{,}100 \\
\quad\emph{$+$\,off-screen}$^{\rm b}$ & & --- & 1{,}481 & --- & --- & --- & 1{,}086 & --- \\
\midrule
Total   &         & 92 & 189{,}792 & 753{,}244 & 36{,}974 & 22{,}552 & 8{,}243 & 4{,}684 \\
\bottomrule
\end{tabular*}
\begin{tablenotes}%
\item[$^{\rm a}$]~Annotated videos: \texttt{video\_part\_002} of cases 017, 074, 082, 088, and 154.
\item[$^{\rm b}$]~Additional frames sampled near off-screen-indicator events to balance the arm-digit distribution for detector training. Only their indicator labels are used.
\end{tablenotes}
\end{table*}

The private collection comprises recorded Xi videos from the university hospitals in Dresden (24 cases, 54 videos) and Heidelberg (20 cases, 20 videos).
Frames were sampled at 0.2~fps, excluding out-of-body sequences, yielding the \textbf{\privateset{}} dataset of 134{,}538 annotated frames from the 74 videos of these 44 surgical cases.

In the annotations, a pod is determined by its upper border, a popup by its column and vertical extent, and a banner by its lower border, with the active-image boundary supplying the remaining edges.
For each instrument pod, we annotated the arm digit, pod type, instrument or system-message label, state, and yellow- and blue-pedal activation.
Endoscope pods received arm-digit and state labels.
Popup and banner boxes were annotated several times per distinct message, and every recurrence of the same text received the message's average box dimensions, computed per dataset.

Off-screen and tool-association indicators were annotated as object instances with bounding boxes and arm digits.
Off-screen indicators additionally received an active or inactive state.
A corner-wrapped off-screen indicator was represented by two boxes sharing one instance identifier.

From official documentation, we constructed a reference catalog to normalize the text rendered in the pods.
The catalog maps each rendered instrument name, including localized stapler reload-color variants, to a canonical label.
It also includes localized system messages that may replace the instrument name in a pod, preventing such messages from being matched to visually similar instrument names.
For each instrument, the catalog records the available pedal-controlled actions.
The annotated data contain 30 of the 50 instruments represented in the catalog.

Annotations were produced by two PhD-level researchers familiar with robotic-surgery video and the Xi interface.
Each frame was reviewed by one rater, with raters working on non-overlapping subsets.
Automated localization, OCR, visual clustering, and preliminary classification were used to propose candidate annotations, but every label used for training or evaluation was manually reviewed.
Arm digits were proposed from the pod column, which agreed with the rendered digit everywhere except one SurgVU video containing a genuine arm reassignment.
For the affected segment, we labeled the arm digits manually.

\subsection{Frame-Level Parsing}\label{sec:frame-level-parsing}
\subsubsection{Recovering the Display Layout}\label{sec:scaffold-localization}

The fixed scaffold is localized using a training-free layout procedure.
Mono Xi recordings letterbox the image, so each frame is first cropped to its \textit{active-image region} by thresholding non-black pixels at intensity greater than 10 and taking their bounding box.
The cropped image is then divided into four equal-width columns corresponding to the four pod positions.

Within each column, pods and popups form a vertical stack of rectangles separated by thin horizontal borders.
We identify these borders by computing the vertical image gradient over the lower half of the column using a $3\times3$ Sobel kernel.
A row becomes a border candidate when its gradient magnitude exceeds the configured threshold across at least 90\% of the column width.
One border produces several candidate rows, because the border line has two intensity transitions and each transition is several rows wide in the decoded frame.
Candidate rows that lie within 5~px of one another join into a run.
Each run becomes one border at its mean row.

The borders are interpreted from the image bottom upward.
The region between the image bottom and the first border is the status pod, and each following region is a popup.
The scan terminates when no further border occurs within one quarter of the active-image height above the previous border.
Regions below the minimum expected element height or implausibly close to the active-image bottom are discarded.

System-status banners are localized using the same border-detection procedure over the upper half of the active image, applied across its full width and interpreted from the top downward.
All geometric thresholds are expressed relative to active-image height, so the same configuration applies \textit{across video resolutions}.
The procedure needs no per-video or per-dataset calibration.

\subsubsection{Reading States, Digits, and Text}\label{sec:pod-reading}
Pod state and pedal activation are determined from color-coded subregions of the localized pods.
Similar to the color thresholds of Sato et al.~\cite{sato2025objective}, each rule measures the fraction of pixels whose hue and saturation lie within a target color band and activates when this fraction exceeds a fixed threshold.
In contrast to parsing at fixed frame coordinates, the rules are applied relative to the detected pod boundaries.

Instrument-pod state is read from the square region containing the arm digit.
A sufficient fraction of saturated teal indicates an active arm, and saturated yellow a warning.
Otherwise, the pod is classified as inactive.
Pedal activation is read from the corresponding cells at the right edge of the pod.
The small colored marker that remains visible when a pedal is not pressed is excluded from the measurement region.

The arm digit is classified from a grayscale crop of the arm-digit square using a compact CNN.
Endoscope state is read in two stages because its active and inactive appearance differs from that of instrument pods.
A color rule first identifies warning states, after which a binary classifier distinguishes active from inactive endoscope pods.

Text fields are read by applying OCR to native-resolution crops.
Instrument names are recognized from two crops that exclude the arm-digit region.
A wide crop keeps the pedal cells, since names of instruments without pedal functions may extend to the pod's right edge.
A narrow crop drops them, since pedal labels may dominate short names.
The OCR result with the stronger catalog match is retained.

Instrument text is normalized using token-level fuzzy matching~\cite{max_bachmann_2025_15133267} against the reference catalog.
This corrects minor OCR errors, maps rendered strings to canonical instrument identities, and retrieves the pedal functions available for the recognized instrument.
For most instruments, the catalog uniquely determines the function assigned to each pedal.
Where one pedal color may represent different actions depending on instrument state, the printed pedal-cell label is recognized separately and matched against the corresponding catalog entries.

Popup and banner text is considered open-ended and is therefore not matched against a closed catalog.
The recognized text is lowercased and returned without semantic normalization, together with the region and timestamp.
As an exception, popup text matching the account-name template is flagged (Section~\ref{sec:res-redaction}).

\subsubsection{Detecting Detached Indicators}\label{sec:detached-indicators}

Off-screen and tool-association indicators are localized using two separate object detectors.

The off-screen detector predicts hazard-striped bar segments, with active and inactive indicators represented as separate detection classes.
The arm digit is not included in the detector classes because it occupies only a small part of the bar and may be obscured.
Instead, a separate classifier processes crops from both ends of each detected segment.
It produces one response for each arm digit, takes the strongest response across the two ends, and may abstain when neither end contains a readable digit.

Because the annotations record an indicator's digit but not which end is readable, the digit reader is trained with multiple-instance supervision~\cite{dietterich1997solving}, optimizing the maximum response over both end crops against the annotated digit.
Bar interiors, solid corner regions, indicators without a readable digit, and random image crops serve as negatives that teach the classifier to abstain.
For a corner-wrapped indicator, the detected segments are combined into one instance before assigning the arm digit and state.

The tool-association detector predicts the indicator bounding box and associated arm digit directly, using the arm digit as the detection class.
It operates on the full active image because these indicators may occur throughout the endoscopic scene and at different scales.

\subsection{From Frames to Per-Arm Records}\label{sec:temporal-outputs}
\begin{figure*}[htb]
\centerline{\includegraphics[width=\linewidth]{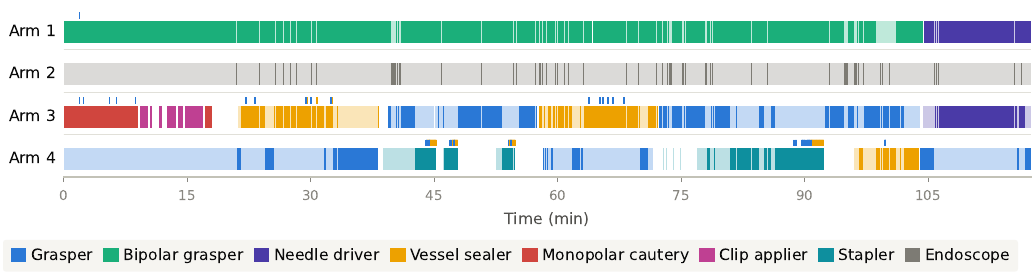}}
\caption{Example instrument timeline recovered by \hudini{} from SurgVU case 017, video part 002. Each row is one arm, colored by the functional class of the mounted instrument. Saturated color marks intervals where the arm is under surgeon control, and ticks above a row mark pedal presses.\label{fig:timeline}}
\end{figure*}
Within each frame, the displayed arm digit links the pod readings and the detached indicators of the same arm.

During video processing, each signal is sampled at its own rate, and every reading is stored with its video timestamp and confidence score.
Between readings, a field keeps its most recent value (carry-forward), so it lags the display by at most one sampling interval.
Only a definite reading changes it.
A recognized instrument name replaces the current one, a visibly empty pod clears it, and a failed recognition changes nothing.

Two kinds of rules then correct the stored readings (Section~\ref{sec:res-corrections} quantifies their effect).
Frame rules resolve contradictions within one frame, namely a pedal press on a pod that holds no instrument, a press on a pedal that has no action for the mounted instrument, or one arm digit claimed by two pods.
Series rules remove flickers from one field's history, namely an arm state or an arm digit that holds for less than 0.15\,s.
The corrections never overwrite the raw readings, and both records remain available.

Finally, the corrected records are run-length encoded into per-arm intervals of instrument presence, arm activity, and pedal events (Figure~\ref{fig:timeline}).

\subsection{Training and Implementation}\label{sec:training-implementation}
All thresholds and model checkpoints were fixed before final evaluation.
Unless otherwise stated, components operate on native-resolution crops from the active-image region.
Training and validation data were drawn exclusively from the private collection, with 11 videos held out for validation, corresponding to an approximately 85/15 split.
The public datasets were reserved for testing and are reported separately.
Checkpoints were selected on the validation data.
The optimizer settings of all trained components are listed in Table~\ref{tab:training-config}.

\begin{table}[!h]
\caption{Optimizer settings of all trained components, all trained with AdamW. The classifiers use a cosine learning-rate schedule with weight decay $10^{-4}$, while the detectors keep the RF-DETR library defaults for schedule and weight decay. FGL: fine-grained localization loss~\cite{ICLR2025_6cf58a87}. \label{tab:training-config}}
\footnotesize
\setlength{\tabcolsep}{3pt}%
\begin{tabular*}{\columnwidth}{@{\extracolsep\fill}lllll@{}}
\toprule
\textbf{Component} & \textbf{Loss} & \textbf{LR} & \textbf{Batch} & \textbf{Epochs} \\
\midrule
Arm-digit classifier       & CE            & $10^{-3}$        & 256     & 32 \\
Endoscope-state classifier & CE            & $3\times10^{-4}$ & 128     & 32 \\
Off-screen digit reader    & BCE$^{\rm a}$ & $10^{-3}$        & 64 bags & 32 \\
Off-screen detector        & FGL           & $10^{-4}$        & 16      & $\leq50$$^{\rm b}$ \\
Tool-association detector  & FGL           & $10^{-4}$        & 16      & $\leq50$$^{\rm b}$ \\
\bottomrule
\end{tabular*}
\begin{tablenotes}
\item[$^{\rm a}$]~Over the per-digit sigmoid heads: a multiple-instance term on the bag logits plus an all-zeros term on negative crops, count-balanced.
\item[$^{\rm b}$]~Early stopping on validation with patience 10, retaining the EMA weights of the best validation checkpoint.
\end{tablenotes}
\end{table}

\textbf{Layout and color rules.} These components have no trainable parameters.
Four color thresholds are used for instrument-pod state, warning detection, and activation of the yellow and blue pedals.
These thresholds and the layout parameters were calibrated on the private development data and applied unchanged to all public datasets.

\textbf{Text recognition.} We use the tiny variant of PP-OCRv6~\cite{zhang2026ppocrv6} without upscaling.
The acceptance threshold of the catalog matching was selected on the validation data.

\textbf{Arm-digit reader.} A compact VGG-style CNN~\cite{simonyan2015very} with 6{,}076 parameters, applied to $24\times24$ grayscale crops.
Because the available training set contains many near-duplicate frames, crops were sampled using strata defined by acquisition center, pod type, pod state, and digit.
Augmentation comprised small translations, brightness and contrast changes, and JPEG-compression artifacts.

\textbf{Endoscope-state classifier.} An ImageNet-pretrained MobileNetV4~\cite{qin2025mobilenetv4,russakovsky2015imagenet}\footnote{\texttt{mobilenetv4\_conv\_small.e2400\_r224\_in1k} checkpoint from timm~\cite{rw2019timm}.\label{fn:timm}} fine-tuned on $32\times192$ endoscope-pod crops.
Warning pods were excluded because they are handled by the color rule.
Class-balanced sampling compensated for the rarity of active endoscope pods, which represent approximately 3\% of the endoscope annotations.

\textbf{Indicator detectors.} Off-screen and tool-association indicators are localized using separate RF-DETR-nano detectors~\cite{robinson2026rfdetr}, fine-tuned at input resolutions of 704 and 576 pixels, respectively.
Horizontal flipping was used for the off-screen detector, whose classes encode only active or inactive state, but omitted for the tool-association detector because mirrored digits are not valid examples.
Both detectors use a confidence threshold of 0.5 at inference.

\textbf{Off-screen digit reader.} The reader starts from the same pretrained MobileNetV4 checkpoint\textsuperscript{\ref{fn:timm}} as the endoscope-state classifier and ends in four independent sigmoid heads.

\textbf{Implementation.} The framework was implemented in Python with PyTorch.
Classifiers were trained on a single NVIDIA RTX A5000 GPU and detectors on a single NVIDIA RTX PRO 5000 Blackwell GPU.

\subsection{Evaluation Protocol and Metrics}\label{sec:evaluation-protocol}
Unless stated otherwise, evaluations are frame-based, because most annotated public data consist of individual frames without reliable temporal continuity.
Components are evaluated separately on each public dataset.
To quantify the effect of the correction rules, we parsed the five SurgVU videos once each and compared the resulting records with and without them (Section~\ref{sec:res-corrections}).
That parse decoded at 10\,fps, and the pod state, arm digit, and pedal reads ran on every decoded frame, so the signals the rules judge were sampled at 10\,Hz.

Scaffold localization is evaluated by comparing predicted and annotated horizontal borders.
A pod, popup, or banner border is considered correct when its vertical error is at most 0.005 times the active-image height.
Precision, recall, and F1 are reported separately for each element type.
Popups and banners are evaluated for localization only because their text is open-ended and language-dependent.

Pod state is scored by accuracy and macro-F1, and arm-digit classification by the same metrics over all pods.
We additionally report a column-index baseline that assigns each pod the number of its image column.

Yellow- and blue-pedal activations are evaluated as separate binary tasks using accuracy and the F1 score of the activated class.
Instrument identity is evaluated after catalog normalization using classification accuracy, with empty pods as a separate class.
To isolate the contribution of catalog matching, we also report raw OCR accuracy.
A raw recognition is correct when the lowercased and whitespace-normalized text from either crop, after removing any stapler reload-color suffix, exactly matches the annotated rendered name.
For an empty pod, both crops must return empty text.

The two object detectors are evaluated using box-level mean average precision over IoU thresholds from 0.5 to 0.95 (mAP$_{50:95}$).
At the deployed confidence threshold of 0.5, we additionally report precision, recall, and F1, matching predictions and annotations at $\mathrm{IoU}\geq0.5$.
Evaluation includes indicator-free frames, which dominate real video, and we therefore also report false positives on them.

Off-screen indicators are evaluated at both box and instance levels.
A corner-wrapped pair of annotated segments represents one indicator instance, and an instance is considered detected when at least one segment is matched.
Active or inactive state is evaluated per detected instance, using the state of the highest-confidence matched segment if predictions disagree.

For the tool-association detector, the arm digit is the detection class, so incorrect arm assignments contribute directly to the detection metrics.
The off-screen digit reader is evaluated both on ground-truth indicator instances and end-to-end on detector-proposed instances (Table~\ref{tab:detectors}).
Finally, component runtime is measured as average wall-clock time per call (Table~\ref{tab:runtime}).

\begin{table*}[!h]
\caption{Reading accuracy for pod signals on the three public test datasets. \label{tab:reading}}
\small
\begin{tabular*}{\textwidth}{@{\extracolsep\fill}lllrrrr@{}}
\toprule
\textbf{Signal} & \textbf{Method} & \textbf{Metric} & \textbf{DSAD} & \textbf{hSDB-instr.} & \textbf{SurgVU} & \textbf{n} \\
\midrule
Pod state, instrument pods & color rule            & accuracy / macro-F1  & 99.99 / 99.99 & 100.0 / 100.0 & 99.99 / 99.99 & 161{,}319 \\
Pod state, endoscope pods  & color rule $+$ CNN    & accuracy / macro-F1  & 100.0 / 100.0 & 99.99 / 99.97 & 99.95 / 99.78 & 53{,}773 \\
\midrule
Arm digit                  & CNN                   & accuracy / macro-F1  & 100.0 / 100.0 & 100.0 / 100.0 & 100.0 / 100.0 & 215{,}092 \\
Arm digit                  & column-index baseline & accuracy             & 100.0 & 100.0 & 99.61 & 215{,}092 \\
\midrule
Pedal, yellow              & color rule            & accuracy / F1 & 100.0 / 100.0 & 100.0 / 100.0 & 100.0 / 100.0 & 161{,}319 \\
Pedal, blue                & color rule            & accuracy / F1 & 99.99 / 99.95 & 100.0 / 100.0 & 99.94 / 98.40 & 161{,}319 \\
\midrule
Instrument identity        & best-of-two raw OCR & accuracy             & 62.3 & 94.0 & 55.4 & 161{,}319 \\
                  & \hfill \emph{$+$ catalog matching}  & accuracy             & 99.79 & 100.0 & 99.57 & 161{,}319 \\
\bottomrule
\end{tabular*}
\end{table*}

\section{Results}\label{sec:results}
\subsection{Layout and Reading Accuracy}
The training-free layout procedure transferred to the three public test datasets without dataset-specific adjustment.
At a border tolerance of $0.005$ of the active-image height, pod-border F1 was at least $99.9\%$ and banner-border F1 at least $99.4\%$ on every dataset, while popup-border F1 reached $98.0\%$ on DSAD, $98.5\%$ on hSDB-instrument, and $95.3\%$ on SurgVU.
Increasing the tolerance to $0.01$ or $0.02$ shifted the scores by less than one point, so the remaining errors are mostly missed or spurious elements rather than small localization offsets.

Table~\ref{tab:reading} summarizes the interpretation of the localized pods.
Instrument-pod state was misclassified in only eight of $161{,}319$ pods, and endoscope-state accuracy was at least $99.95\%$ on every dataset.
Yellow-pedal activation was recovered without error.
Blue-pedal F1 ranged from $98.40\%$ to $100.0\%$.
The remaining errors occurred in partially filled pedal cells sampled during press onset or release.

The arm-digit classifier correctly read every annotated pod.
The column-index baseline matched this performance on DSAD and hSDB-instrument but misclassified the 328 SurgVU pods affected by the arm reassignment.

Catalog normalization produced the largest improvement among the pod-reading components, lifting accuracy from $55.4$--$94.0\%$ for raw OCR to $99.57$--$100.0\%$.

\subsection{Detecting Detached Indicators}\label{sec:res-detached-indicator-detection}
\begin{figure}[!t]
\centerline{\includegraphics[width=\linewidth]{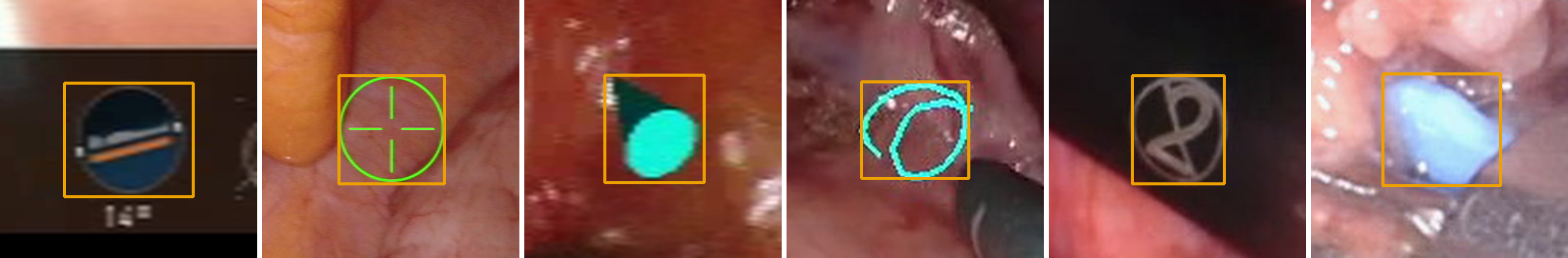}}
\caption{Tool-association false positives, one crop per pattern with per-dataset counts. From left: integrated-table icon (35 DSAD, 6 SurgVU), targeting crosshair (5 DSAD, 4 SurgVU), virtual pointer (4 DSAD), hand-drawn telestration circle (9 SurgVU), training-instrument shaft emblem (47 SurgVU), and blue suture thread (15 hSDB-instrument). Nine further detections are other scene objects (1 DSAD, 8 hSDB-instrument). Counts include repeats of one event on neighboring frames.\label{fig:toolassoc-fp}}
\end{figure}

Both detached-indicator detectors generalized across datasets, with box mAP$_{50:95}$ between $88.6$ and $99.2$ and instance recall of at least $99.1\%$ (Table~\ref{tab:detectors}).
The exception was tool-association precision on DSAD, which dropped to $75.2\%$, for an F1 of $85.8\%$.
Its false-positive rate per indicator-free frame was similar in magnitude to that observed on SurgVU, indicating that the lower precision was amplified by the small number of positive DSAD instances.
We inspected every tool-association false positive and found a small number of recurring patterns (Figure~\ref{fig:toolassoc-fp}).
On DSAD, only one false positive came from the surgical scene.
The rest fired on elements the interface itself renders, led by the integrated-table icon in the bottom status bar.
On hSDB-instrument and SurgVU, most false positives were scene objects, among them suture-thread loops and a round emblem printed on the shafts of training instruments.
Every pattern shares at least one of the badge's three attributes, the teal color, the disc shape, and the glyph.
All these elements are rare in the training videos, so the detector never learned them as negatives.

The active or inactive state of detected off-screen indicators was correct in at least $99.9\%$ of instances.
The tool-association arm digit was correct in at least $99.2\%$.
Combined with the separate digit reader, $97.7\%$ to $98.5\%$ of annotated off-screen indicators were detected and assigned the correct arm digit end-to-end.

Residual errors were concentrated in adjoining or partly occluded indicators.
Adjacent off-screen bars were occasionally merged into one detection, causing one instance to be missed or exposing the neighboring bar end to the digit reader.
Digit assignment also failed when both printed digits were hidden by a popup or absorbed into the solid corner region of a wrapped indicator.

\begin{table*}[!h]
\caption{Detection of detached indicators over all annotated frames (indicator-free frames in parentheses). mAP is box-level, while precision, recall, and F1 are instance-level at confidence 0.5, matched at $\mathrm{IoU}\geq0.5$. FP/1k: false positives per 1{,}000 indicator-free frames. Attribute: accuracy of the off-screen state or tool-association arm digit on detected instances. Digit\textsubscript{GT}: digit-reader accuracy on ground-truth indicators, abstentions counting as errors. Digit\textsubscript{E2E}: annotated indicators detected and assigned the correct digit.\label{tab:detectors}}
\small
\begin{tabular*}{\textwidth}{@{\extracolsep\fill}llrrrrrrrrr@{}}
\toprule
\textbf{Detector} & \textbf{Dataset} & \textbf{Frames} & \textbf{mAP$_{50:95}$} & \textbf{Prec.} & \textbf{Rec.} & \textbf{F1} & \textbf{$\downarrow$FP/1k} & \textbf{Attribute} & \textbf{Digit\textsubscript{GT}} & \textbf{Digit\textsubscript{E2E}} \\
\midrule
Off-screen       & DSAD        & 13{,}195\,(12{,}721) & 92.0 & 92.6 & 99.7  & 96.0 & 2.04 & 100.0 & 100.0 & 97.7 \\
                 & hSDB-instr. & 19{,}314\,(18{,}671) & 88.6 & 97.0 & 99.1  & 98.0 & 0.27 & 99.9  & 99.4  & 98.5 \\
                 & SurgVU      & 21{,}264\,(20{,}321) & 92.0 & 94.7 & 99.7  & 97.2 & 0.89 & 100.0 & 98.5  & 98.2 \\
\midrule
Tool-association & DSAD        & 13{,}195\,(13{,}086) & 92.6 & 75.2 & 100.0 & 85.8 & 3.44 & 99.2  & ---   & ---  \\
                 & hSDB-instr. & 19{,}314\,(19{,}066) & 92.0 & 92.1 & 100.0 & 95.9 & 1.21 & 100.0 & ---   & ---  \\
                 & SurgVU      & 21{,}264\,(20{,}200) & 99.2 & 94.6 & 100.0 & 97.2 & 3.27 & 99.7  & ---   & ---  \\
\bottomrule
\end{tabular*}
\end{table*}

\subsection{Effect of the Correction Rules}\label{sec:res-corrections}
The rules fired 84 times over the six hours of the five SurgVU videos, 64 times on an arm-state flicker, twice on an arm-digit flicker, and 18 times on an implausible pedal press.
Visual inspection confirmed all but one firing as a removed misread.
The corrections removed 143 spurious transitions, 128 of them from the 5{,}171 raw arm-state runs.
At the 63{,}791 pod instants of the 1\,fps annotation grid, accuracy was identical in both views, 99.99\% for the arm state and 99.87\% for the instrument.
The grid rarely samples the sub-second flickers the rules remove, so the corrections cleaned the transitions without changing the state at any annotated instant.

\subsection{Detecting Privacy-Sensitive Popups}\label{sec:res-redaction}

The Xi renders a notification when an energy preset is applied on the integrated electrosurgical generator (ERBE VIO dV 2.0 in our collection).
This popup contains the configured account name.
When the account name is the real name of the operating surgeon, or otherwise identifying, the popup carries this identity into the video.
\hudini{} flags frames whose recognized popup text matches this message in its English rendering, \textit{$\langle$name$\rangle$'s `$\langle$x$\rangle$' Energy Preset Applied}, or its German rendering, which matches the locale of our recordings.
We screened the entire private collection.
The screening flagged six of the 44 cases, one episode each, spread across the procedures rather than confined to the start of a recording.
Trimming video beginnings would therefore not remove the identifying text.
For each flagged frame, \hudini{} returns the popup bounding box, so only the popup needs redaction and the rest of the frame stays intact.
The screening function ships with the framework for use on any collection before sharing.

\subsection{Runtime}\label{sec:res-runtime}

Running all components sequentially on every frame, the naive worst case, took 170.4\,ms per frame (5.9\,fps) on benchmark frames containing four pods and an average of 7.3 OCR regions (Table~\ref{tab:runtime}).
The total was dominated by OCR and the two detectors.
During video processing, the active-image region is cached and OCR and detector components run at configurable cadences, so that their full cost is not incurred on every frame.
All components together used less than 1.2\,GB of GPU memory, measured on a 4\,GB laptop GPU (NVIDIA RTX A500).

\begin{table}[!h]
\caption{Per-component runtime, averaged over 1{,}000 frames of SurgVU case 082 (1280$\times$720) on an NVIDIA RTX PRO 5000 Blackwell (CPU: Intel Xeon Gold 6348). Frames were pre-loaded into memory and all components ran on every frame, so the totals are a naive worst case without caching or batching.\label{tab:runtime}}
\footnotesize
\begin{tabular*}{\columnwidth}{@{\extracolsep\fill}llr@{}}
\toprule
\textbf{Component} & \textbf{Runs per} & \textbf{Time/call} \\
\midrule
\grouplabel{CPU} \\
Active-region recovery          & frame           & 5.5\,ms \\
Pod $+$ popup segmentation      & frame           & 1.6\,ms \\
Banner scan                     & frame           & 0.6\,ms \\
Pod-state $+$ pedal color rules & instrument pod  & 0.2\,ms \\
\addlinespace
\grouplabel{GPU} \\
Endoscope-state CNN             & endoscope pod   & 4.4\,ms \\
Arm-digit CNN                   & pod             & 0.7\,ms \\
Text recognition                & text element    & 15.7\,ms \\
Off-screen detector             & frame           & 17.7\,ms \\
Tool-association detector       & frame           & 18.5\,ms \\
Off-screen digit reader         & detected indicator & 5.2\,ms \\
\midrule
All components, single frame    & frame & 170.4\,ms\enspace(5.9\,fps) \\
\bottomrule
\end{tabular*}
\end{table}

\section{Discussion}\label{sec:discussion}
Our evaluation shows that the targeted interface elements can be read from archived video with near-perfect accuracy, on recording setups unseen in training, with hSDB-instrument and SurgVU from fully external centers.

\textbf{Limitations.} The overlay must be present in the recording.
Capturing the display is optional, and video archived without it contains none of the state we recover.
Where it is present, the framework is tuned to default Xi footage in German and English system locales.
Normalizing popup and banner text, which we currently report as raw recognized strings, would additionally require message catalogs per system language.
The Xi's TilePro multi-image mode changes the screen layout entirely and breaks the geometric assumptions of the framework.
The instrument catalog is closed-world.
Recognized text snaps to the nearest known entry, so an instrument missing from the catalog is not reported as unknown but may be matched to a similar known name.
We cannot rule out that instruments are missing.

We further expect accuracy to drop on strongly compressed or low-resolution footage, where thin borders and small glyphs degrade first, although we have not quantified this.
The layout pass is not learned and accepts any sufficiently long horizontal edge as a border, so scene structures that mimic one can produce spurious pods or popups.
Even its bottom-anchored geometry can be violated by the system itself, which renders the interface along the top edge for a few frames after a $180^\circ$ endoscope flip.
Finally, we recover the displayed state, not the device state.
A parsed timestamp marks the moment the interface rendered a change, not the moment the surgeon or the system acted, and every recovered timestamp therefore contains the latency between action and rendering.
The action itself leaves no trace in the video.
A visible scene effect, for example coagulation after an energy press, can show that the display lags, but it follows the action at its own unknown delay and appears only under favorable conditions.
A measurement would require an external reference, such as robot logs or an instrumented pedal~\cite{weerasinghe2026midasa}.

\textbf{Outlook.} The display renders more signals than we currently parse, including the endoscope-pod readouts (laser state of Firefly indocyanine-green fluorescence imaging, endoscope type, digital zoom), the assignment of hand controls to arms, and the indicators of further pedals such as clutch and arm swap.
The Xi also renders additional transient elements we do not yet detect, such as the virtual pointer and telestration lines, which are natural extensions of the detached-indicator detectors.
A single detector trained on all interface elements could replace the framework's front end and distill its hand-built assumptions into a model.
Our current parser can generate the training labels for this at scale, and a learned front end would be robust to exactly the failures described above.
Finally, other commercial systems such as the Medtronic Hugo and CMR Versius render similar state overlays, and as their recordings become publicly available~\cite{consortium2026openhembodiment}, the display-parsing approach could carry over.

\section{Conclusion}\label{sec:conclusion}
We presented \hudini, which turns the da Vinci Xi's surgeon-facing display back into the structured system state it renders, recovering instrument identity, activity, foot-pedal activation, and the detached instrument-visibility indicators from archived video alone.
Across three public datasets that we annotated for interface parsing, all components transferred without dataset-specific tuning.
The result is a general-purpose toolkit for working with archived Xi video.
Existing collections can be enriched with per-arm system-state metadata without manual annotation effort, screened for identifying display content before sharing, and curated by what happened during surgery rather than by what an annotator can spot.
The framework, the model weights, and the interface annotations are released under a permissive open-source license.

\bmsubsection*{Author Contributions}
\textbf{Claas de Boer}: conceptualization, methodology, software, validation, formal analysis, investigation, data curation, visualization, project administration, writing -- original draft.
\textbf{Gregor Just}: conceptualization, data curation, writing -- review \& editing.
\textbf{Alexander C. Jenke}: conceptualization, methodology, investigation.
\textbf{Simon L. Crämer}: methodology, investigation.
\textbf{Johanna Brandenburg}: resources, investigation.
\textbf{Antonia Kraneis}: resources.
\textbf{André Schulze}: resources.
\textbf{Rosa Klotz}: resources.
\textbf{Martin Wagner}: resources, investigation, writing -- review \& editing.
\textbf{Sebastian Bodenstedt}: supervision.
\textbf{Stefanie Speidel}: supervision, funding acquisition, writing -- review \& editing.

\bmsubsection*{Acknowledgments}
This work is supported by the project ``Next Generation AI Computing (gAIn)'', funded by the Bavarian Ministry of Science and the Arts and the Saxon Ministry for Science, Culture, and Tourism.
Funded by the German Research Foundation (DFG, Deutsche Forschungsgemeinschaft) as part of Germany's Excellence Strategy -- EXC 2050/2 -- Project ID 390696704 -- Cluster of Excellence ``Centre for Tactile Internet with Human-in-the-Loop'' (CeTI) of TUD Dresden University of Technology.

\bmsubsection*{Financial Disclosure}
The authors have no relevant financial interests to disclose.

\bmsubsection*{Conflicts of Interest}
The authors declare no conflicts of interest.

\bmsubsection*{Data Availability Statement}
The source code, the trained models, and the interface annotations for the public datasets are openly available at \href{https://github.com/claasdeboer/hudini}{github.com/claasdeboer/hudini}, \href{https://huggingface.co/nct-tso/hudini}{huggingface.co/nct-tso/hudini}, and \href{https://huggingface.co/datasets/nct-tso/hudini-annotations}{huggingface.co/datasets/nct-tso/hudini-annotations}.

\bibliography{references}

\end{document}